\documentclass{article}

\usepackage[dblblindworkshop, final]{neurips_2026}
\workshoptitle{AI for Drug Discovery: Bridging the Translation Gap}

\makeatletter
\renewcommand{\@trackname}{%
  \centering
  \@neuripsordinal\ Conference on Neural Information Processing Systems (NeurIPS \@neuripsyear)\\\par
}
\makeatother

\usepackage[utf8]{inputenc} 
\usepackage[T1]{fontenc}    
\usepackage{hyperref}       
\usepackage{url}            
\usepackage{booktabs}       
\usepackage{float}          
\usepackage{placeins}       
\usepackage{dblfloatfix}    
\usepackage{afterpage}      
\usepackage{amsfonts}       
\usepackage{nicefrac}       
\usepackage{microtype}      
\usepackage{xcolor}         
\usepackage{graphicx}       

\definecolor{promptgreen}{HTML}{1E7A5B}

\newcommand{\modelmark}[1]{\raisebox{-0.25ex}{\includegraphics[height=2.4ex]{#1}}\hspace{0.5em}}
\newcommand{\geminimark}{\modelmark{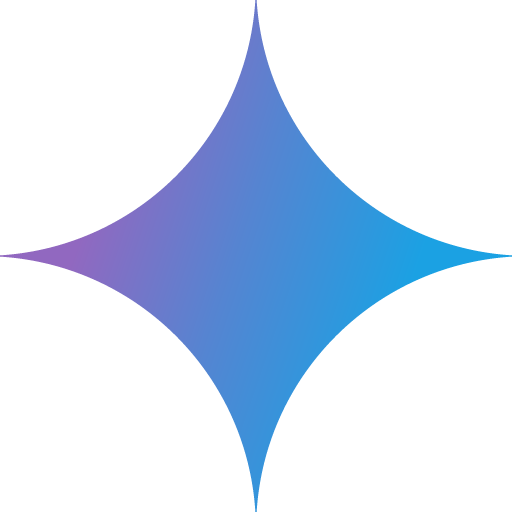}}
\newcommand{\claudemark}{\modelmark{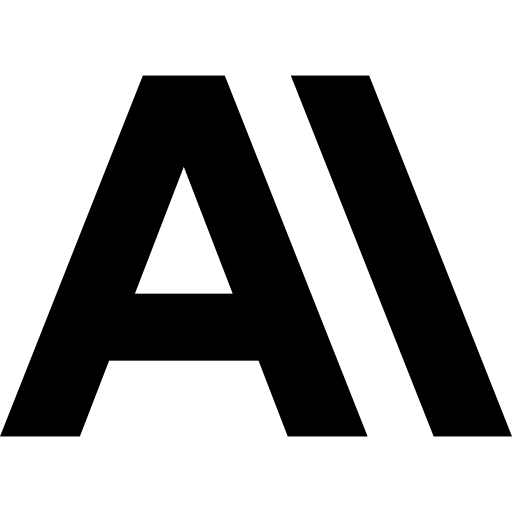}}
\newcommand{\gptmark}{\modelmark{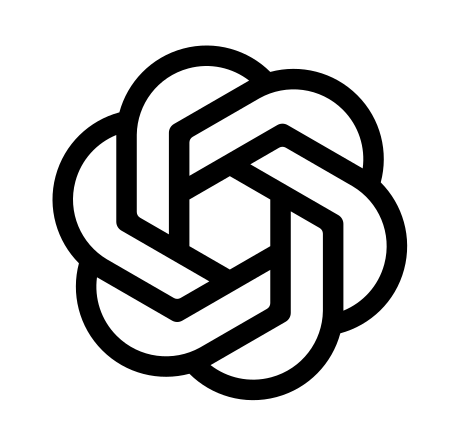}}
\newcommand{\qwenmark}{\modelmark{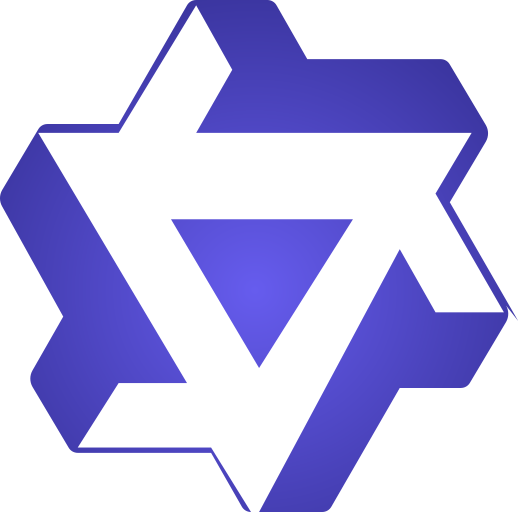}} 
\newcommand{\musemark}{\raisebox{-0.25ex}{\includegraphics[height=2.4ex,width=2.4ex,keepaspectratio]{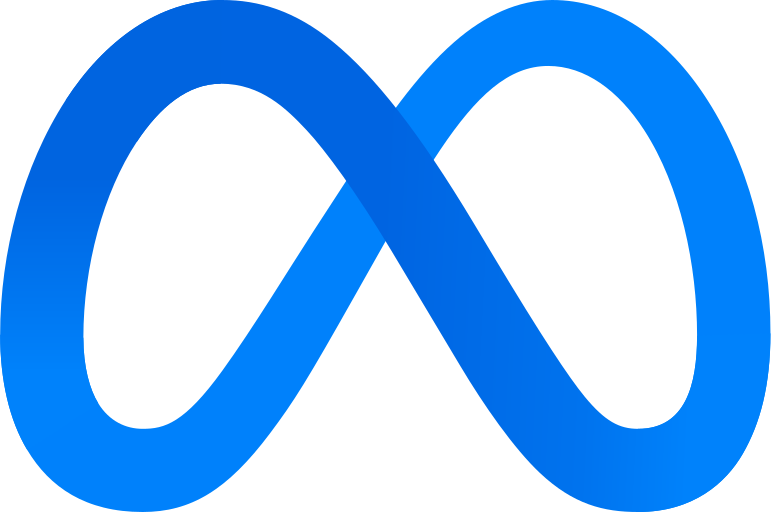}}\hspace{0.5em}} 
\newcommand{\xaimark}{\modelmark{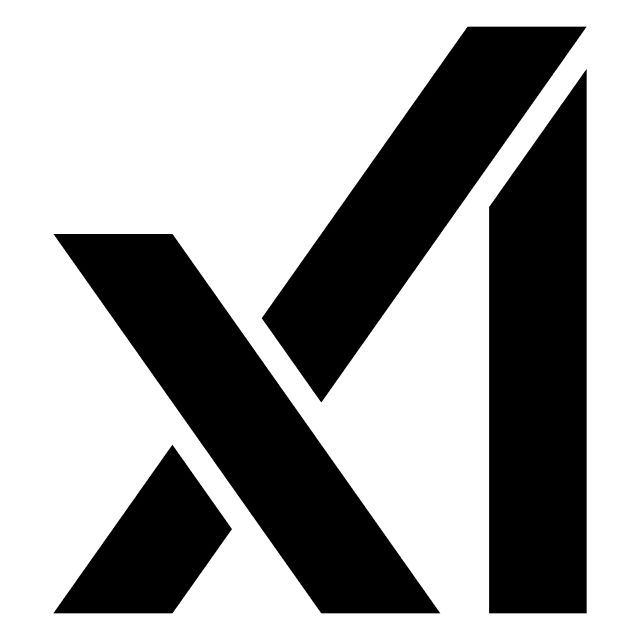}}   
\newcommand{\zaimark}{\modelmark{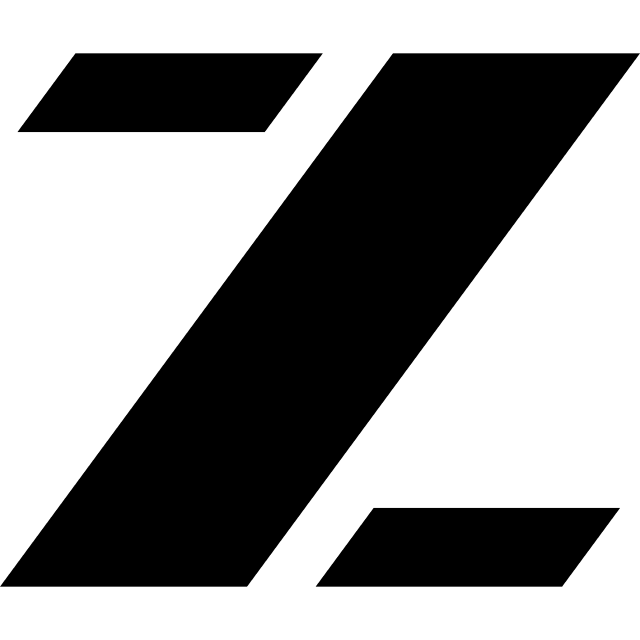}}   
\newcommand{\kimimark}{\modelmark{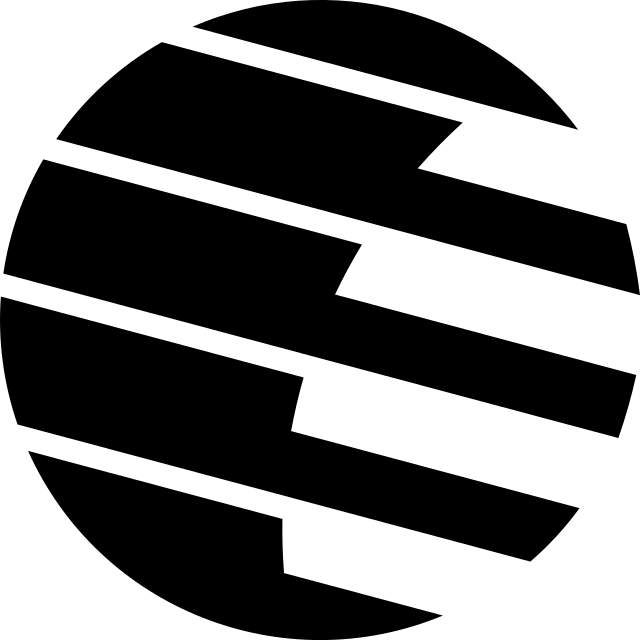}}   

\IfFileExists{fontawesome5.sty}{%
  \usepackage{fontawesome5}%
  \newcommand{\githubmark}{\faGithub\hspace{0.35em}}%
}{%
  \newcommand{\githubmark}{}%
}

\usepackage[most]{tcolorbox}
\usepackage{needspace}

\definecolor{tagfg}{HTML}{2E3A46}
\definecolor{asotagbg}{HTML}{E9EDF5}
\definecolor{sirnatagbg}{HTML}{E9F3EC}
\newcommand{\asotag}[1]{%
  \tcbox[on line, colback=asotagbg, colframe=asotagbg, boxrule=0pt, arc=1.2mm,
        left=0.8mm, right=0.8mm, top=0.2mm, bottom=0.2mm]{%
    {\color{tagfg}\small #1}%
  }%
}
\newcommand{\sirnatag}[1]{%
  \tcbox[on line, colback=sirnatagbg, colframe=sirnatagbg, boxrule=0pt, arc=1.2mm,
        left=0.8mm, right=0.8mm, top=0.2mm, bottom=0.2mm]{%
    {\color{tagfg}\small #1}%
  }%
}

\NewTCBListing{promptbox}{ O{} O{Prompt} }{%
  enhanced,
  colback=green!3!white,
  colframe=promptgreen,
  colbacktitle=promptgreen,
  coltitle=white,
  fonttitle=\bfseries\footnotesize,
  title={#2},
  boxed title style={boxrule=0pt,boxsep=0.4mm,left=0.6mm,right=0.6mm,top=0.5mm,bottom=0.5mm},
  after title={},
  before upper={\vspace{1.0mm}},
  boxrule=0.8pt,
  arc=2mm,
  boxsep=0.5mm,
  left=2mm,right=2mm,top=0mm,bottom=1mm,
  before skip=6pt,after skip=6pt,
  listing only,
  listing options={
    basicstyle=\ttfamily\footnotesize,
    breaklines=true,
    columns=fullflexible,
    keepspaces=true,
    aboveskip=0pt,
    belowskip=0pt
  },
  #1,
}
\NewTCBListing{promptboxsmall}{ O{} O{Prompt} }{%
  enhanced,
  breakable,
  colback=green!3!white,
  colframe=promptgreen,
  colbacktitle=promptgreen,
  coltitle=white,
  fonttitle=\bfseries\footnotesize,
  title={#2},
  boxed title style={boxrule=0pt,boxsep=0.4mm,left=0.6mm,right=0.6mm,top=0.45mm,bottom=0.45mm},
  after title={},
  before upper={\vspace{0.8mm}},
  boxrule=0.8pt,
  arc=2mm,
  boxsep=0.5mm,
  left=2mm,right=2mm,top=0mm,bottom=1mm,
  before skip=6pt,after skip=6pt,
  listing only,
  listing options={
    basicstyle=\ttfamily\scriptsize,
    breaklines=true,
    columns=fullflexible,
    keepspaces=true,
    aboveskip=0pt,
    belowskip=0pt
  },
  #1,
}

\title{OligoBench: Benchmarking Foundation Models for Biological Feature Discovery in Oligonucleotide Design}

\author{%
  Pedram Hosseini\thanks{Corresponding authors:
    \href{mailto:pedram.hosseini@snorkel.ai}{\texttt{pedram.hosseini@snorkel.ai}},
    \href{mailto:ph@collagebio.com}{\texttt{ph@collagebio.com}}.} \\
  Collage Bio, Snorkel AI \\
  \And
  Alexander J. Kral \\
  Collage Bio \\
  \And
  Poorya Hosseini\footnotemark[1] \\
  Collage Bio \\
}

\begin{document}

\maketitle
\setcounter{footnote}{0}

\raggedbottom

\begin{abstract}
Machine learning approaches to oligonucleotide design typically predict activity from predefined molecular representations, leaving much of the biological context of the RNA target outside the representation-learning problem. We introduce OligoBench, a framework for benchmarking whether general-purpose foundation models can autonomously discover biologically informative features for oligonucleotide design. Rather than predicting activity directly, models receive an oligonucleotide and its complete target transcript, without the binding site or activity label, and return executable feature functions evaluated through fixed downstream predictors. Across four activity datasets spanning antisense oligonucleotides (ASOs) and siRNAs, foundation models from multiple model families consistently improve over oligonucleotide-only baselines. The models recover relevant target context, construct distinct representations, and produce clear differences in predictive gains across model families and datasets. OligoBench provides a reusable benchmarking framework for comparing biological feature-discovery capabilities across foundation models and for extending evaluation to new model generations, RNA-targeting modalities, datasets, and prediction endpoints. Fully reproducible code for running the experiments, and for evaluating any new model in the same harness, is available at \githubmark\url{https://github.com/CollageBio/OligoBench}.
\end{abstract}

\afterpage{%
  \clearpage
  \begingroup
  \setlength{\dbltextfloatsep}{6pt}%
  \setlength{\dblfloatsep}{6pt}%
  \begin{figure*}[t]
    \centering
    \includegraphics[width=0.85\textwidth]{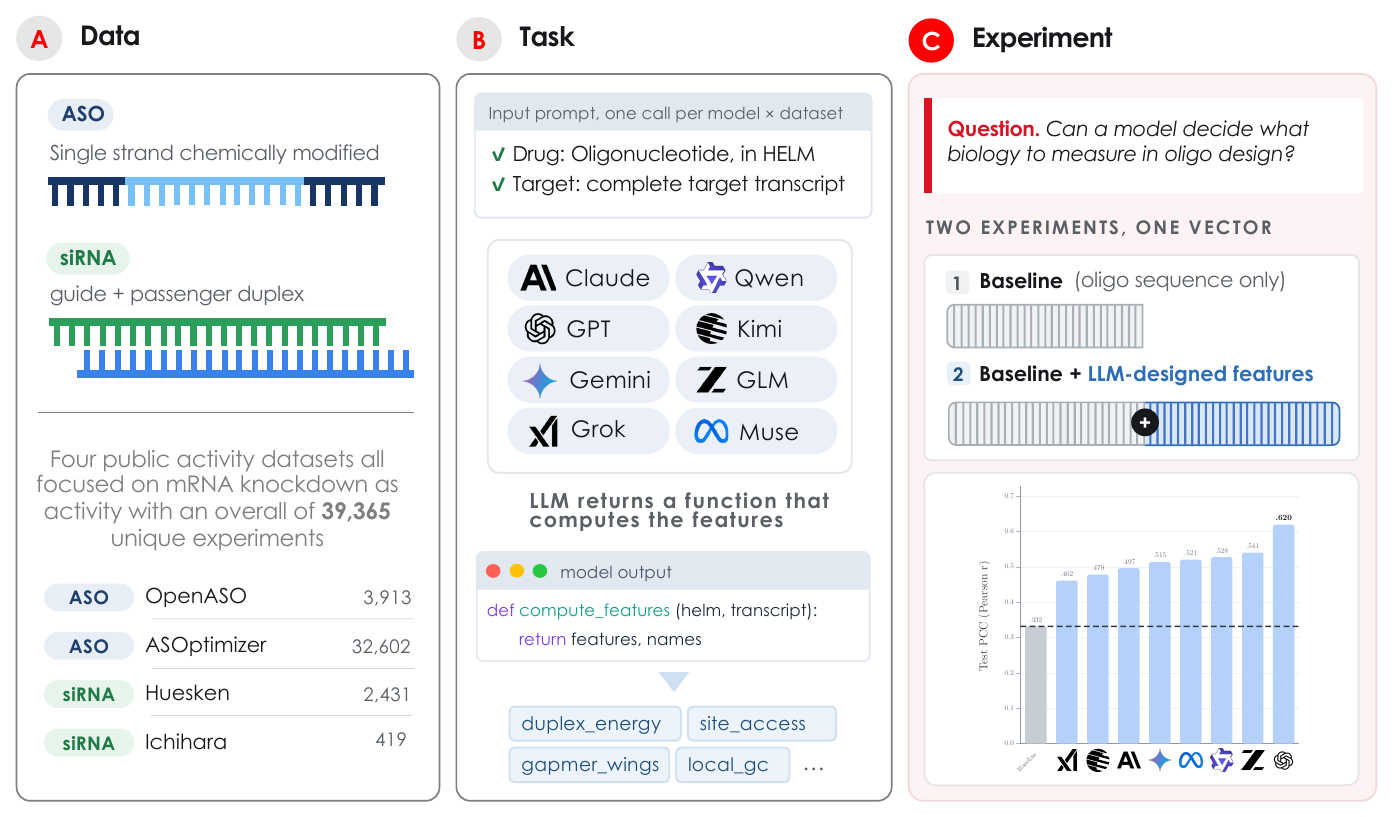}
    \caption{The OligoBench framework for benchmarking foundation models on biological feature discovery in oligonucleotide design.}
    \label{fig:overview}
  \end{figure*}
  \endgroup
}
\section{Introduction}
Machine learning is increasingly used to prioritize therapeutic molecules by learning relationships between molecular representations and experimental outcomes \citep{catacutan2024machine,huang2021therapeutics,vamathevan2019applications}. In oligonucleotide drug discovery \citep{leckie2025integrating}, benchmarks such as OligoGym typically encode the oligonucleotide itself using $k$-mers, one-hot representations, or related sequence descriptors to predict activity \citep{rotrattanadumrong2025oligogym}. These representations are useful for molecular design but do not explicitly capture the target transcript or its biological context. RNA-targeting oligonucleotides provide a useful setting in which to study this limitation. Antisense oligonucleotides (ASOs) bind complementary RNA to alter gene expression, splicing, or translation \citep{crooke2021antisense,egli2023chemistry}, while small interfering RNAs (siRNAs) use a complementary guide strand to direct RNA silencing \citep{egli2023chemistry,huesken2005design,ichihara2007thermodynamic}. For ASOs, this benchmark focuses on target RNA knockdown, as occurs through RNase H-mediated degradation. Splice switching and other steric-blocking applications are outside its scope. In both modalities, molecules targeting the same transcript can differ substantially in activity because of sequence, chemistry, hybridization thermodynamics, target accessibility, RNA structure, and experimental context \citep{mcquisten2007identification,matveeva2003thermodynamic,hill2026accurately,liu2026asocompass,huesken2005design,ichihara2007thermodynamic}.

Computational oligonucleotide design has progressed from sequence motifs and thermodynamic rules \citep{mcquisten2007identification,matveeva2003thermodynamic} to increasingly context-aware machine-learning models. ASOptimizer incorporates sequence and chemical modification \citep{hwang2024asoptimizer}, exon-skipping models use researcher-defined sequence and transcript descriptors \citep{zhu2023ensemble}, OligoAI jointly models ASO sequence, chemistry, dosage, and local target-RNA context \citep{hill2026accurately}, and ASOCompass adds experimental and biological context \citep{liu2026asocompass}. Related siRNA models use sequence and duplex thermodynamics \citep{huesken2005design,ichihara2007thermodynamic}, while OligoGym benchmarks models and featurization strategies across oligonucleotide modalities \citep{rotrattanadumrong2025oligogym}. These approaches demonstrate the value of richer context, but the representation itself remains largely specified in advance. General-purpose foundation models allow us to ask a different question: can a model determine what biological information should be represented and where to extract it from? Recent work has evaluated large language models for direct ASO efficacy prediction \citep{sundar2026benchmarking}, while domain-specific encoders such as RiNALMo and ChemBERTa learn representations through pretraining \citep{penic2025rinalmo,chithrananda2020chemberta}. Here, instead, foundation models act as feature-discovery engines: given an oligonucleotide in HELM notation and its complete target transcript, they must autonomously identify relevant biological context and convert it into predictive features.

We introduce OligoBench to measure this capability. Each model receives only the oligonucleotide and complete target transcript, without the activity label, gene name, binding site, or precomputed target descriptors, and returns an executable feature function. The resulting features augment a published oligonucleotide-only baseline and are evaluated using fixed downstream predictors and identical splits, isolating differences in the representations constructed by the foundation models. Across four OligoGym activity datasets spanning ASOs and siRNAs \citep{rotrattanadumrong2025oligogym}, we benchmark multiple foundation-model families under matched inputs and evaluation protocols. The models autonomously recover relevant target context and improve prediction over oligonucleotide-only baselines, with substantial differences across models and datasets. Because the underlying task and evaluation are held constant, OligoBench provides a reusable framework for comparing and tracking biological feature-discovery capabilities across model families, datasets, modalities, and future model generations.

\section{Method}
 
\subsection{Datasets}
\label{sec:datasets}

We build OligoBench on
\textbf{OligoGym}~\citep{rotrattanadumrong2025oligogym}\footnote{Released by its
authors at \url{https://github.com/Roche/OligoGym}}, a curated collection of twelve
machine-learning-ready oligonucleotide datasets encoded in HELM notation, which also publishes benchmark results across nine model families and four
featurization schemes. Out of these datasets, we select those that meet two conditions for our experiments here: the endpoint must be
on-target activity, and the target gene must be recorded, since the transcript is the quantity our experiments vary. The four that satisfy them (Table~\ref{tab:datasets}, with the excluded eight in Appendix~\ref{app:datasets}) vary along the axes that shape what we can claim. The ASO pair covers both sampling regimes: OpenASO is chemically
uniform but sparse at $46$ compounds per target, while ASOptimizer is far larger and chemically diverse but concentrated on $18$ targets.
Huesken~\citep{huesken2005design} and Ichihara~\citep{ichihara2007thermodynamic} are unmodified and chemically
uniform, which separates the sequence question from the chemistry question, and differ by nearly an order of magnitude in size, so together they show how far a result survives a reduction in data. The second modality then lets us ask whether a finding belongs to antisense oligonucleotides specifically or to oligonucleotide design more broadly.

\begin{table}[h]
\centering
\caption{The list of datasets evaluated in OligoBench . ``Meas.'' is the number of
measurements in the released file and ``Used'' the number we retain, which drops
only rows whose target gene has no cached reference transcript.}
\label{tab:datasets}
\small
\begin{tabular}{lllccc}
\toprule
Dataset & Modality & OligoGym key & Meas. & Used & Targets \\
\midrule
OpenASO     & ASO   & \texttt{mcquisten\_2007\_1} & 3{,}913  & 3{,}912  & 85 \\
ASOptimizer & ASO   & \texttt{hwang\_2024\_1}     & 32{,}602 & 30{,}749 & 18 \\
Huesken     & siRNA & \texttt{ichihara\_2007\_1}  & 2{,}431  & 2{,}431  & 30 \\
Ichihara    & siRNA & \texttt{ichihara\_2007\_2}  & 419      & 407      & 11 \\
\bottomrule
\end{tabular}
\end{table}

\subsection{Baselines}
\label{sec:baselines}

Every feature set designed by a Large Language Model (LLM), which we call the designer of that set, is measured against a baseline that uses no LLM and sees no target, so a reported gain is exactly the value of the target information the model chose to extract.

\paragraph{Paper reproduction.} We first check our implementation against the
published OligoGym benchmark, so that a difference reported later is a property
of the features being compared rather than of our implementation. On the ASO
datasets we sweep eight featurizers rather than adopting OligoGym's per-model
choice, so that a preference of ours is discovered rather than inherited; the
sweep selects their featurizer, \texttt{kmer\_123\_mod}, in both cases. On the
siRNA datasets the published winner is a CNN run against one-hot encodings only,
so there is no featurizer axis to sweep and we reproduce that cell directly.
Four of the five cells reproduce within $0.022$ PCC, the exception being
Ichihara, our smallest dataset (Appendix~\ref{app:baselines}).

\paragraph{The oligonucleotide-only baseline.} The comparator for the LLM arms
reuses that reproduction directly, so the encoding is \emph{identical} to
OligoGym's: \texttt{kmer\_123\_mod} on the ASO datasets---$k$-mer counts for
$k \in \{1,2,3\}$ including modified-monomer counts, so sugar and linkage are
encoded rather than discarded ($87$ features on OpenASO, $151$ on
ASOptimizer)---and OligoGym's own per-dataset random-forest one-hot encoding on
the siRNA datasets ($210$ features on Huesken, $266$ on Ichihara). A gain
measured against a baseline the published work never ran would establish nothing
about how it compares to published practice.

Our benchmark runs depart from that reproduction in two ways. The first is which
rows we keep: every measurement whose target gene has a cached reference
transcript that we could download from NCBI (Table~\ref{tab:datasets}), without requiring that the
oligonucleotide can be located on that transcript. Filtering on that condition,
as a target-aware baseline must, discards half of ASOptimizer and does so
non-randomly, because the genes a reverse-complement search handles well are
over-represented among the survivors. Locating the site is part of the task we
set the model (Section~\ref{sec:llm-design}), not a precondition for entering
the benchmark. The second is the predictor, fixed to a random forest at the
reproduction's hyperparameters on all four datasets so that the feature set is
the only quantity varying across our comparisons; on the siRNA datasets this is
not OligoGym's best model, and Appendix~\ref{app:sirna-cnn} repeats those arms
under the model that is. Evaluation follows OligoGym's \texttt{random} protocol
throughout, five independent $20\%$ test draws with the mean PCC reported, and
we refit the baseline inside every run so that each gain is measured on
identical rows and draws (Appendix~\ref{app:baselines}).

\subsection{The LLM feature-discovery task}
\label{sec:llm-design}

The baseline above encodes the oligonucleotide and nothing else. The central
task of OligoBench (Figure~\ref{fig:overview}) hands a designer the target as well and asks it to decide
what about that target is worth measuring, so that what we score is the model's
judgement rather than its ability to predict activity directly. We show it two
columns and no others: the oligonucleotide in HELM notation, which is the same
string the baseline is featurized from, and the complete reference transcript of
the gene it targets, given whole. We do not ship the bases separately, since
HELM already contains them, so the designer receives exactly the information the
baseline encodes, and that is what makes the gain interpretable. Where the
oligonucleotide binds is neither given nor mentioned, so locating it, or judging
that locating it is not worthwhile, is part of what we measure.

We build the frame from an allowlist rather than by dropping known-bad columns,
so assay covariates are absent by construction; this matters because
concentration alone correlates with the endpoint at $r=0.23$ on ASOptimizer.
Returned features are concatenated onto the baseline and never substituted for
it, and we score the combined matrix under the protocol used throughout. The
siRNA datasets follow the identical procedure with their own task text, and
every designer runs at its provider's highest reasoning setting with a
$128{,}000$-token budget. Appendix~\ref{app:prompts} lists the exact identifiers
and settings (Table~\ref{tab:llms}), the full text of what we send, and the
sandbox the generated code executes in.

\section{Results and analysis}
\label{sec:results}

Table~\ref{tab:llm-design-results} reports every designer that returned a
working function. \emph{Every one improves on the
oligonucleotide-only baseline on every dataset}: by $+0.130$ to $+0.288$ PCC on
OpenASO, $+0.025$ to $+0.031$ on ASOptimizer, $+0.033$ to $+0.090$ on Huesken
and $+0.150$ to $+0.222$ on Ichihara. GPT 5.6 Sol leads on three of the four datasets and returns the widest feature sets ($506$, $665$, $225$ and $187$, in that order); the
exception is ASOptimizer, the dataset on which the designers are least separable, where Kimi K3 takes the lead by $0.002$ PCC.

\begin{table}[t]
\centering
\caption{LLM-designed features appended to modality-specific baselines (test
Pearson correlation coefficient, PCC; OligoGym random-split protocol, random
forest). $\Delta$ is the gain over the baseline refitted in the same run; $n_f$
is the number of features returned.}
\label{tab:llm-design-results}
\small
\begin{tabular}{lcccccc}
\toprule
\asotag{ASO} & \multicolumn{3}{c}{OpenASO ($n=3{,}912$)} & \multicolumn{3}{c}{ASOptimizer ($n=30{,}749$)} \\
\cmidrule(lr){2-4} \cmidrule(l){5-7}
Designer LLM & PCC & $\Delta$ & $n_f$ & PCC & $\Delta$ & $n_f$ \\
\midrule
ASO-only (baseline) & $0.332$ & --- & $87$ & $0.644$ & --- & $151$ \\
\midrule
\xaimark Grok 4.6            & $0.462$ & $+0.130$ & $26$  & $0.674$ & $+0.030$ & $31$  \\
\kimimark Kimi K3            & $0.479$ & $+0.147$ & $33$  & $\mathbf{0.675}$ & $\mathbf{+0.031}$ & $37$  \\
\claudemark Claude Opus 5    & $0.497$ & $+0.164$ & $80$  & $0.674$ & $+0.030$ & $79$  \\
\geminimark Gemini 3.7 Flash & $0.515$ & $+0.182$ & $41$  & $0.673$ & $+0.029$ & $42$  \\
\musemark Muse Spark 1.2     & $0.521$ & $+0.189$ & $33$  & $0.669$ & $+0.025$ & $32$  \\
\qwenmark Qwen3.8 Max        & $0.528$ & $+0.196$ & $27$  & $0.674$ & $+0.030$ & $41$  \\
\zaimark GLM-5.3             & $0.541$ & $+0.209$ & $4$   & $0.670$ & $+0.026$ & $27$  \\
\gptmark GPT 5.6 Sol         & $\mathbf{0.620}$ & $\mathbf{+0.288}$ & $506$ & $0.673$ & $+0.029$ & $665$ \\
\midrule
\sirnatag{siRNA} & \multicolumn{3}{c}{Huesken ($n=2{,}431$)} & \multicolumn{3}{c}{Ichihara ($n=407$)} \\
\cmidrule(lr){2-4} \cmidrule(l){5-7}
Designer LLM & PCC & $\Delta$ & $n_f$ & PCC & $\Delta$ & $n_f$ \\
\midrule
siRNA-only (baseline) & $0.590$ & --- & $210$ & $0.440$ & --- & $266$ \\
\midrule
\musemark Muse Spark 1.2     & $0.623$ & $+0.033$ & $24$  & $0.640$ & $+0.201$ & $24$  \\
\kimimark Kimi K3            & $0.640$ & $+0.050$ & $111$ & $0.620$ & $+0.181$ & $71$  \\
\qwenmark Qwen3.8 Max        & $0.649$ & $+0.059$ & $24$  & $0.638$ & $+0.199$ & $26$  \\
\geminimark Gemini 3.7 Flash & $0.654$ & $+0.065$ & $49$  & $0.598$ & $+0.158$ & $52$  \\
\zaimark GLM-5.3             & $0.658$ & $+0.068$ & $95$  & $0.629$ & $+0.189$ & $28$  \\
\xaimark Grok 4.6            & $0.659$ & $+0.069$ & $20$  & $0.613$ & $+0.173$ & $25$  \\
\claudemark Claude Opus 5    & $0.675$ & $+0.085$ & $84$  & $0.590$ & $+0.150$ & $81$  \\
\gptmark GPT 5.6 Sol         & $\mathbf{0.679}$ & $\mathbf{+0.090}$ & $225$ & $\mathbf{0.662}$ & $\mathbf{+0.222}$ & $187$ \\
\bottomrule
\end{tabular}
\end{table}

What the models chose to compute is more informative than the size of the gains.
Each designer returns one feature function per dataset, and thirty-one of those
thirty-two generations arrived at locating the oligonucleotide on its
transcript, each implementing an explicit reverse-complement search in the
generated code: seven of the eight designers on OpenASO, all eight on the other
three datasets. The prompt states that ASOs bind their target by
complementarity, the textbook definition of the molecule class, but it never
suggests searching for that complement and never indicates that any region of
the transcript matters more than another. Bridging from the mechanism to a
positional search, and to measuring the neighborhood of the site it returns, is
the central finding of the benchmark, and it holds across both modalities and
all eight designers. Nor do they apply one recipe: they tune that search to each
dataset. Mismatch-tolerant alignment appears in $6$ of the $16$ siRNA
generations against $4$ of the $16$ ASO ones, the direction the data warrants
since the siRNA target annotations are the less reliable, and three generations
searched several isoforms of the recorded gene. All $16$ siRNA generations
separated the two strands and singled out the guide, most by parsing the HELM
\texttt{StrandType} annotation, though nothing they were sent says the strands
play different roles (Appendix~\ref{app:prompts}). On the ASO datasets seven of
the eight designers also used the chemistry, deriving gapmer architecture,
namely $5'$ and $3'$ wing lengths, gap length and wing asymmetry, together with
per-sugar fractions from the HELM.

How much those shared moves are worth varies sharply across the four datasets,
and Section~\ref{sec:conclusion} takes up why. On OpenASO the gains are large and
widely spread and the widest feature set is the strongest, but the relationship
is not monotone. GLM-5.3 places second at $+0.209$ from four generic features
derived by looping over the schema, two of them constant within a gene and none
reading the transcript positionally. On ASOptimizer the spread nearly vanishes: GPT 5.6 Sol with $665$ features and GLM-5.3 with $27$ land within $0.003$ of each other, which is what a saturating signal looks like once the baseline already encodes chemistry. The siRNA datasets
separate on size---the same features are worth roughly three times as much on
the $407$-row Ichihara ($+0.184$ mean) as on the $2{,}431$-row Huesken
($+0.065$)---as expected when a strong prior substitutes for data.

\section{Conclusion and future work}
\label{sec:conclusion}

In this paper, we introduced OligoBench, a framework for evaluating foundation
models on biological feature discovery in oligonucleotide design. We set out to
test whether a general-purpose foundation model, given an oligonucleotide and
the transcript of its target, can decide what about that target is worth
measuring. Every designer improved on the oligonucleotide-only baseline on all
four datasets, and $31$ of the $32$ generations converged on the same move, one
we never suggested: search the transcript for the molecule's reverse complement,
then measure what surrounds the site they find. Seven of the eight designers went further,
deriving gapmer architecture on the ASO datasets from the HELM string alone, and
all $16$ siRNA generations singled out the guide strand. What distinguishes the
models is not whether they reach that idea but how far they carry it, and the
spread in what it is worth is governed more by the dataset than by the designer.

How much the dataset matters is itself a lesson about measuring feature discovery, and it shapes what comes next. Under OligoGym's \texttt{random}
protocol the same gene appears in training and test, so a feature constant
within a gene lets the predictor approach that gene's mean endpoint instead of
discriminating between oligonucleotides against it; every designer builds such
features, transcript length among them, and several say so plainly in the notes
they return. We report random-split figures for comparability with the published
benchmark, and OligoBench also implements a gene-disjoint split, which holds
every measurement of a gene out of training together; running the two side by
side is the first experiment we plan for the next iteration. We are also standardizing a larger set of oligonucleotide datasets and integrating them with OligoBench, which we believe will add even more insight to the current benchmarks. Moreover, we are extending the pipeline so that a designer can consult the published literature through Model Context Protocol (MCP) tools while it works, testing how these models perform with access to a body of evidence beyond their internal knowledge, closer to what a human researcher would do. We hope that making OligoBench publicly available will contribute to pushing the boundaries of foundation models for oligonucleotide design.


\bibliographystyle{plainnat}
\bibliography{references}

\begin{thebibliography}{18}
\providecommand{\natexlab}[1]{#1}
\providecommand{\url}[1]{\texttt{#1}}
\expandafter\ifx\csname urlstyle\endcsname\relax
  \providecommand{\doi}[1]{doi: #1}\else
  \providecommand{\doi}{doi: \begingroup \urlstyle{rm}\Url}\fi

\bibitem[Catacutan et~al.(2024)Catacutan, Alexander, Arnold, and Stokes]{catacutan2024machine}
Denise~B. Catacutan, Jeremie Alexander, Autumn Arnold, and Jonathan~M. Stokes.
\newblock Machine learning in preclinical drug discovery.
\newblock \emph{Nature Chemical Biology}, 20:\penalty0 960--973, 2024.
\newblock \doi{10.1038/s41589-024-01679-1}.

\bibitem[Chithrananda et~al.(2020)Chithrananda, Grand, and Ramsundar]{chithrananda2020chemberta}
Seyone Chithrananda, Gabriel Grand, and Bharath Ramsundar.
\newblock {ChemBERTa}: Large-scale self-supervised pretraining for molecular property prediction.
\newblock \emph{arXiv preprint arXiv:2010.09885}, 2020.
\newblock URL \url{https://arxiv.org/abs/2010.09885}.

\bibitem[Crooke et~al.(2021)Crooke, Baker, Crooke, and Liang]{crooke2021antisense}
Stanley~T. Crooke, Brenda~F. Baker, Rosanne~M. Crooke, and Xue-Hai Liang.
\newblock Antisense technology: an overview and prospectus.
\newblock \emph{Nature Reviews Drug Discovery}, 20\penalty0 (6):\penalty0 427--453, 2021.
\newblock \doi{10.1038/s41573-021-00162-z}.

\bibitem[Egli and Manoharan(2023)]{egli2023chemistry}
Martin Egli and Muthiah Manoharan.
\newblock Chemistry, structure and function of approved oligonucleotide therapeutics.
\newblock \emph{Nucleic Acids Research}, 51\penalty0 (6):\penalty0 2529--2573, 2023.
\newblock \doi{10.1093/nar/gkad067}.

\bibitem[Hill et~al.(2026)Hill, Jaques, Nair, Whiffin, Wood, Sanders, Oliver, Hill, and Rinaldi]{hill2026accurately}
Barney Hill, Maisie~R. Jaques, Remya~R. Nair, Nicola Whiffin, Matthew J.~A. Wood, Stephan~J. Sanders, Peter~L. Oliver, Alyssa~C. Hill, and Carlo Rinaldi.
\newblock Accurately modeling {RNase H}-mediated antisense oligonucleotide efficacy.
\newblock \emph{Molecular Therapy - Nucleic Acids}, 37\penalty0 (3):\penalty0 103004, 2026.
\newblock \doi{10.1016/j.omtn.2026.103004}.

\bibitem[Huang et~al.(2021)Huang, Fu, Gao, Zhao, Roohani, Leskovec, Coley, Xiao, Sun, and Zitnik]{huang2021therapeutics}
Kexin Huang, Tianfan Fu, Wenhao Gao, Yue Zhao, Yusuf Roohani, Jure Leskovec, Connor~W. Coley, Cao Xiao, Jimeng Sun, and Marinka Zitnik.
\newblock Therapeutics data commons: Machine learning datasets and tasks for drug discovery and development.
\newblock In \emph{Proceedings of the Neural Information Processing Systems Track on Datasets and Benchmarks}, volume~1, 2021.
\newblock URL \url{https://datasets-benchmarks-proceedings.neurips.cc/paper/2021/hash/4c56ff4ce4aaf9573aa5dff913df997a-Abstract-round1.html}.

\bibitem[Huesken et~al.(2005)Huesken, Lange, Mickanin, Weiler, Asselbergs, Warner, Meloon, Engel, Rosenberg, Cohen, Labow, Reinhardt, Natt, and Hall]{huesken2005design}
Dieter Huesken, Joerg Lange, Craig Mickanin, Jan Weiler, Fred Asselbergs, Justin Warner, Brian Meloon, Sharon Engel, Avi Rosenberg, Dalia Cohen, Mark Labow, Mischa Reinhardt, Francois Natt, and Jonathan Hall.
\newblock Design of a genome-wide {siRNA} library using an artificial neural network.
\newblock \emph{Nature Biotechnology}, 23\penalty0 (8):\penalty0 995--1001, 2005.
\newblock \doi{10.1038/nbt1118}.

\bibitem[Hwang et~al.(2024)Hwang, Kwon, Seo, Kim, Lee, Lee, Kim, Kang, and Ryu]{hwang2024asoptimizer}
Gyeongjo Hwang, Mincheol Kwon, Dongjin Seo, Dae~Hoon Kim, Daehwan Lee, Kiwon Lee, Eunyoung Kim, Mingeun Kang, and Jin-Hyeob Ryu.
\newblock Asoptimizer: Optimizing antisense oligonucleotides through deep learning for ido1 gene regulation.
\newblock \emph{Molecular Therapy Nucleic Acids}, 35\penalty0 (2), 2024.

\bibitem[Ichihara et~al.(2007)Ichihara, Murakumo, Masuda, Matsuura, Asai, Jijiwa, Ishida, Shinmi, Yatsuya, Qiao, Takahashi, and Ohno]{ichihara2007thermodynamic}
Masatoshi Ichihara, Yoshiki Murakumo, Akio Masuda, Toru Matsuura, Naoya Asai, Mayumi Jijiwa, Maki Ishida, Jun Shinmi, Hiroshi Yatsuya, Shanlou Qiao, Masahide Takahashi, and Kinji Ohno.
\newblock Thermodynamic instability of {siRNA} duplex is a prerequisite for dependable prediction of {siRNA} activities.
\newblock \emph{Nucleic Acids Research}, 35\penalty0 (18):\penalty0 e123, 2007.
\newblock \doi{10.1093/nar/gkm699}.

\bibitem[Leckie and Yokota(2025)]{leckie2025integrating}
Jamie Leckie and Toshifumi Yokota.
\newblock Integrating machine learning-based approaches into the design of {ASO} therapies.
\newblock \emph{Genes}, 16\penalty0 (2):\penalty0 185, 2025.
\newblock \doi{10.3390/genes16020185}.

\bibitem[Liu et~al.(2026)Liu, Zhuo, Lei, Wu, Han, Wu, Wang, and Xie]{liu2026asocompass}
Shuyu Liu, Jin Zhuo, Shuchang Lei, Tianhao Wu, Jiaxuan Han, Chaoyi Wu, Yanfeng Wang, and Weidi Xie.
\newblock Asocompass: Context-and chemistry-aware activity prediction for transferable antisense oligonucleotide screening.
\newblock \emph{bioRxiv}, pages 2026--08, 2026.

\bibitem[Matveeva et~al.(2003)Matveeva, Mathews, Tsodikov, Shabalina, Gesteland, Atkins, and Freier]{matveeva2003thermodynamic}
O.~V. Matveeva, D.~H. Mathews, A.~D. Tsodikov, S.~A. Shabalina, R.~F. Gesteland, J.~F. Atkins, and S.~M. Freier.
\newblock Thermodynamic criteria for high hit rate antisense oligonucleotide design.
\newblock \emph{Nucleic Acids Research}, 31\penalty0 (17):\penalty0 4989--4994, 2003.
\newblock \doi{10.1093/nar/gkg710}.

\bibitem[McQuisten and Peek(2007)]{mcquisten2007identification}
Kyle~A McQuisten and Andrew~S Peek.
\newblock Identification of sequence motifs significantly associated with antisense activity.
\newblock \emph{BMC bioinformatics}, 8\penalty0 (1):\penalty0 184, 2007.

\bibitem[Peni{\'c} et~al.(2025)Peni{\'c}, Vla{\v{s}}i{\'c}, Huber, Wan, and {\v{S}}iki{\'c}]{penic2025rinalmo}
Rafael~Josip Peni{\'c}, Tin Vla{\v{s}}i{\'c}, Roland~G. Huber, Yue Wan, and Mile {\v{S}}iki{\'c}.
\newblock {RiNALMo}: general-purpose {RNA} language models can generalize well on structure prediction tasks.
\newblock \emph{Nature Communications}, 16:\penalty0 5671, 2025.
\newblock \doi{10.1038/s41467-025-60872-5}.

\bibitem[Rotrattanadumrong and De~Donno(2025)]{rotrattanadumrong2025oligogym}
Rachapun Rotrattanadumrong and Carlo De~Donno.
\newblock {OligoGym}: Curated datasets and benchmarks for oligonucleotide drug discovery.
\newblock In \emph{Advances in Neural Information Processing Systems}, volume~38, 2025.
\newblock URL \url{https://proceedings.neurips.cc/paper_files/paper/2025/hash/4927dd556ff6e49671e3a77ac1f12487-Abstract-Datasets_and_Benchmarks_Track.html}.

\bibitem[Sundar et~al.(2026)Sundar, Wei, and Griesmer]{sundar2026benchmarking}
Abhinit Sundar, Zhi Wei, and Stephen Griesmer.
\newblock Benchmarking large language models for predicting therapeutic antisense oligonucleotide efficacy.
\newblock \emph{bioRxiv}, 2026.
\newblock \doi{10.64898/2026.02.17.706455}.

\bibitem[Vamathevan et~al.(2019)Vamathevan, Clark, Czodrowski, Dunham, Ferran, Lee, Li, Madabhushi, Shah, Spitzer, and Zhao]{vamathevan2019applications}
Jessica Vamathevan, Dominic Clark, Paul Czodrowski, Ian Dunham, Edgardo Ferran, George Lee, Bin Li, Anant Madabhushi, Parantu Shah, Michaela Spitzer, and Shanrong Zhao.
\newblock Applications of machine learning in drug discovery and development.
\newblock \emph{Nature Reviews Drug Discovery}, 18\penalty0 (6):\penalty0 463--477, 2019.
\newblock \doi{10.1038/s41573-019-0024-5}.

\bibitem[Zhu et~al.(2023)Zhu, Chiba, Shimizu, Kunitake, Okuno, Aoki, and Yokota]{zhu2023ensemble}
Alex Zhu, Shuntaro Chiba, Yuki Shimizu, Katsuhiko Kunitake, Yasushi Okuno, Yoshitsugu Aoki, and Toshifumi Yokota.
\newblock Ensemble-learning and feature selection techniques for enhanced antisense oligonucleotide efficacy prediction in exon skipping.
\newblock \emph{Pharmaceutics}, 15\penalty0 (7):\penalty0 1808, 2023.
\newblock \doi{10.3390/pharmaceutics15071808}.

\end{thebibliography}

\appendix

\section{Dataset selection and conventions}
\label{app:datasets}

\paragraph{Selection.} OligoGym contains twelve datasets across three
modalities: seven antisense, four siRNA and one shRNA. Two conditions decide
inclusion, and applying them is exhaustive rather than discretionary. The
endpoint must be on-target knockdown, which excludes the five ASO safety and
immunogenicity datasets, since calcium-oscillation neurotoxicity, caspase
cytotoxicity, functional observational battery score and TLR7/TLR8 activation
are not commensurable with percent knockdown, and it excludes the shRNA screen,
which is scored by a sort-seq fluorescence reporter. The target gene must also
be recorded, since the transcript is the quantity our experiments vary, and that
excludes two siRNA datasets whose target annotation is the sentinel
\texttt{undefined} on every one of their $1{,}263$ rows. Exactly four datasets
satisfy both (Table~\ref{tab:datasets}); Table~\ref{tab:aso-subsets} lists the
eight we set aside. The excluded ASO datasets are additionally too narrow in
target coverage to support conclusions that generalize across targets, with
\texttt{papargyri\_2020\_1} comprising $768$ compounds against a single gene.

\begin{table}[h]
\centering
\caption{The eight OligoGym datasets we exclude, measured from the released
files, with the condition each fails. ``Targets'' counts distinct target
annotations, including non-targeting controls where a dataset carries them; a
dash marks the two datasets whose annotation is the sentinel \texttt{undefined}
on every row. Table~\ref{tab:datasets} gives the four we retain.}
\label{tab:aso-subsets}
\small
\begin{tabular}{llccl}
\toprule
OligoGym key & Modality & Meas. & Targets & Excluded because \\
\midrule
\texttt{moe\_neurotox\_1}     & ASO   & 2{,}437   & 13       & neurotoxicity endpoint \\
\texttt{hagedorn\_2022\_1}    & ASO   & 1{,}825   & 3        & toxicity endpoint \\
\texttt{papargyri\_2020\_1}   & ASO   & 768       & 1        & toxicity endpoint \\
\texttt{alharbi\_2020\_1}     & ASO   & 192       & 4        & immunomodulation endpoint \\
\texttt{alharbi\_2020\_2}     & ASO   & 192       & 4        & immunomodulation endpoint \\
\texttt{martinelli\_2023\_1}  & siRNA & 907       & ---      & no target gene recorded \\
\texttt{shmushkovich\_2018\_1}& siRNA & 356       & ---      & no target gene recorded \\
\texttt{knott\_2014\_1}       & shRNA & 291{,}551 & 17{,}802 & sort-seq reporter endpoint \\
\bottomrule
\end{tabular}
\end{table}

\paragraph{Label conventions.} The ASO datasets use opposite orientations:
ASOptimizer reports percent inhibition, where larger values indicate greater
potency, whereas OpenASO reports residual activity on $[0,1]$, where $0$ denotes
complete knockdown. We preserve each dataset's native scale, and because PCC measures agreement
between prediction and measurement, orientation does not affect any reported
comparison. For the
same reason, no score is comparable across datasets; only the gain within a
dataset is.

\paragraph{Target counts.} We measure 85 distinct non-null target symbols in
OpenASO, against the 86 reported by \citet{rotrattanadumrong2025oligogym}; the difference is one
record with a missing target, which we exclude rather than treat as its own
category.

%
%

\section{The siRNA arms under OligoGym's best model}
\label{app:sirna-cnn}

Table~\ref{tab:llm-design-results} fixes the predictor to a random forest so that
one model family spans all four datasets. That choice makes the four columns of
that table directly comparable, but it leaves one question open, and this
appendix answers it.

\paragraph{Why this experiment exists.} A gain is only as impressive as the
baseline it is measured against, and a random forest is not the strongest
baseline available on the siRNA datasets. OligoGym's own sweep finds a
convolutional network on the full one-hot encoding to be the best configuration
on both---$0.639$ on Huesken and $0.464$ on Ichihara, against the forest's
$0.590$ and $0.440$ (Appendix~\ref{app:baselines}). If the designed features
merely rediscover what a well-tuned sequence model already extracts, they should
add little once that CNN is the comparator. Running the siRNA arms against it is
therefore the harder test, and the one a reader sceptical of the main result
should want to see.

\paragraph{What was run.} The siRNA arms of
Table~\ref{tab:llm-design-results}, repeated with the CNN in place of the forest
and everything else held fixed: same two datasets, same eight designers, same
prompt, same random-split protocol, same baseline-refitted-in-run definition of
$\Delta$. The generations are a \emph{second, independent set}: the prompt says
nothing about the downstream predictor, so each cell was generated afresh rather
than rescored, and the feature counts differ from the main table's accordingly.
The two tables therefore cannot be read as isolating the effect of the
predictor---generation and predictor vary together---but each is internally
consistent on its own terms.

\paragraph{What it shows.} Against the CNN the picture is much flatter (Table~\ref{tab:llm-design-sirna-cnn}).
The mean gain falls to $+0.012$ on Huesken and $+0.050$ on Ichihara, from $+0.065$ and
$+0.184$ under the forest; seven of the eight designers move the Huesken CNN by
less than $0.01$, and three of the sixteen generations fall slightly below the
baseline. GPT 5.6 Sol is the exception on both datasets and by a wide margin,
$+0.068$ and $+0.113$.

We read this as a statement about the baseline rather than about the features. A
CNN tuned on a one-hot encoding of the duplex already extracts most of what the
designers recover from the duplex itself; what remains is the target context,
and on these datasets only the widest feature set exploits enough of it to show
through. The honest summary is that the siRNA gains in the main table are real
but are measured against a predictor weaker than the published state of the art,
and that only one designer clearly improves on that state of the art.

\begin{table}[h]
\centering
\caption{The siRNA arms scored under OligoGym's published best siRNA model
(OligoBench CNN on \texttt{ohe\_full}, its per-dataset hyperparameters), test PCC
under the random-split protocol. An independent generation per cell, not a
rescoring of Table~\ref{tab:llm-design-results}'s features. Rows are ordered as in
that table so the two can be read side by side.}
\label{tab:llm-design-sirna-cnn}
\small
\begin{tabular}{lcccccc}
\toprule
 & \multicolumn{3}{c}{Huesken ($n=2{,}431$)} & \multicolumn{3}{c}{Ichihara ($n=407$)} \\
\cmidrule(lr){2-4} \cmidrule(l){5-7}
Designer LLM & PCC & $\Delta$ & $n_f$ & PCC & $\Delta$ & $n_f$ \\
\midrule
siRNA-only (baseline) & $0.639$ & --- & $378$ & $0.464$ & --- & $266$ \\
\midrule
\musemark Muse Spark 1.2     & $0.648$ & $+0.009$ & $28$  & $0.436$ & $-0.028$ & $36$  \\
\kimimark Kimi K3            & $0.640$ & $+0.001$ & $31$  & $0.514$ & $+0.050$ & $29$  \\
\qwenmark Qwen3.8 Max        & $0.647$ & $+0.008$ & $36$  & $0.506$ & $+0.042$ & $110$ \\
\geminimark Gemini 3.7 Flash & $0.646$ & $+0.008$ & $44$  & $0.556$ & $+0.093$ & $42$  \\
\zaimark GLM-5.3             & $0.632$ & $-0.007$ & $105$ & $0.450$ & $-0.014$ & $62$  \\
\xaimark Grok 4.6            & $0.641$ & $+0.002$ & $47$  & $0.531$ & $+0.068$ & $24$  \\
\claudemark Claude Opus 5    & $0.644$ & $+0.005$ & $126$ & $0.541$ & $+0.077$ & $84$  \\
\gptmark GPT 5.6 Sol         & $\mathbf{0.707}$ & $\mathbf{+0.068}$ & $244$ & $\mathbf{0.577}$ & $\mathbf{+0.113}$ & $180$ \\
\bottomrule
\end{tabular}
\end{table}

\section{Baseline reproduction}
\label{app:baselines}

\paragraph{Protocol.} OligoGym's \texttt{random} evaluation draws five test sets
of $20\%$ each. Their implementation reshuffles the index inside every iteration
before slicing, so the five sets are independent samples rather than a
partition, and the split is neither seeded nor grouped by compound. We replicate
this, seeding only so that our own runs are reproducible. Reference values are
taken from the $45{,}950$-run results file released with their code rather than
from the paper's tables: a value is the mean over the five splits within one
complete configuration, maximized over configurations. The two sources agree in
$15$ of the $16$ cells of the paper's Table~2 for these datasets, the one
exception being a model family we do not use.

\paragraph{Setup.} On the ASO datasets we sweep eight featurizers---$k$-mer
counts for $k \in \{1\}, \{1,2\}, \{1,2,3\}$, each with and without
modified-monomer counts, and one-hot encoding over nucleobase alone and over
nucleobase, sugar and backbone---against the tree ensembles that are the
published winners on these datasets. On the siRNA datasets the published winner
is a CNN on the full one-hot encoding, and the released results run it against
that encoding only, so there is no featurizer axis to sweep and we reproduce the
cell directly. Model hyperparameters are held at the paper's values throughout,
so that the featurizer axis is isolated; this is why our values sit slightly
below figures maximized over a full hyperparameter sweep.

Table~\ref{tab:baselines} gives the head-to-head reproduction and
Table~\ref{tab:baselines-full} the featurizer sweep behind it. Our sweep selects
\texttt{kmer\_123\_mod} in all three ASO cells, which is the paper's choice in
each. Every cell is run three times; the reported spread is the population
standard deviation over those runs.

\paragraph{Rows entering the LLM arms.} The reproduction runs on the released
files in full. The arms of Table~\ref{tab:llm-design-results} instead run on every measurement whose target
gene has a cached reference transcript, dropping only those for which we hold
none: $3{,}912$ of $3{,}913$ on OpenASO (one record carries no target symbol),
$30{,}749$ of $32{,}602$ on ASOptimizer ($1{,}851$ measurements against a viral
target with no human RefSeq entry, plus two non-targeting controls), all
$2{,}431$ on Huesken, and $407$ of $419$ on Ichihara ($12$ rows whose target
annotation is the sentinel \texttt{undefined}). The baseline and the LLM arm of a
given run always see the identical rows, so no reported gain is affected by this
filter.

\begin{table}[h]
\centering
\caption{The published best configuration per dataset, and our value at that
same configuration (test PCC, OligoGym random-split protocol), as mean $\pm$
standard deviation over three independent runs. On ASOptimizer the paper reports
random forest and XGBoost tied at $0.64\pm0.01$ and we reproduce both; random
forest is the predictor used for every arm in this paper. On both siRNA datasets
the published winner is a CNN on a one-hot encoding over nucleobase, sugar and
backbone, reproduced here with OligoGym's own architecture and per-dataset
hyperparameters, which differ between the two.}
\label{tab:baselines}
\small
\begin{tabular}{lllcc}
\toprule
Dataset & Modality & Configuration & Published & Ours ($3$ runs) \\
\midrule
OpenASO     & ASO   & Random forest, \texttt{kmer\_123\_mod} & $0.354$ & $0.332 \pm 0.002$ \\
ASOptimizer & ASO   & Random forest, \texttt{kmer\_123\_mod} & $0.636$ & $0.640 \pm 0.000$ \\
ASOptimizer & ASO   & XGBoost, \texttt{kmer\_123\_mod}       & $0.638$ & $0.639 \pm 0.000$ \\
Huesken     & siRNA & CNN, \texttt{ohe\_full}                & $0.654$ & $0.640 \pm 0.001$ \\
Ichihara    & siRNA & CNN, \texttt{ohe\_full}                & $0.563$ & $0.472 \pm 0.020$ \\
\bottomrule
\end{tabular}
\end{table}

\begin{table}[h]
\centering
\caption{The ASO featurizer sweep, test PCC under the OligoGym random-split
protocol, as mean over three independent runs; ``pub.'' is the corresponding
value in the released results file. Our sweep winner is bold and coincides with
the paper's choice in all three cells. Deviations are small and mostly negative,
consistent with comparing one hyperparameter setting against a best-of-sweep
figure; the short $k$-mer featurizers on OpenASO are the exception, where we
score above the released values.}
\label{tab:baselines-full}
\small
\begin{tabular}{lrrrrrr}
\toprule
 & \multicolumn{2}{c}{OpenASO, RF} & \multicolumn{2}{c}{ASOptimizer, RF} & \multicolumn{2}{c}{ASOptimizer, XGB} \\
\cmidrule(lr){2-3} \cmidrule(lr){4-5} \cmidrule(l){6-7}
Featuriser & ours & pub. & ours & pub. & ours & pub. \\
\midrule
\texttt{ohe\_base}       & $0.217$ & $0.258$ & $0.568$ & $0.572$ & $0.551$ & $0.558$ \\
\texttt{ohe\_full}       & $0.229$ & $0.285$ & $0.581$ & $0.581$ & $0.577$ & $0.575$ \\
\texttt{kmer\_1\_nomod}   & $0.275$ & $0.233$ & $0.427$ & $0.439$ & $0.424$ & $0.434$ \\
\texttt{kmer\_1\_mod}     & $0.297$ & $0.251$ & $0.525$ & $0.530$ & $0.520$ & $0.523$ \\
\texttt{kmer\_12\_nomod}  & $0.310$ & $0.321$ & $0.596$ & $0.599$ & $0.589$ & $0.590$ \\
\texttt{kmer\_12\_mod}    & $0.325$ & $0.338$ & $0.623$ & $0.625$ & $0.615$ & $0.614$ \\
\texttt{kmer\_123\_nomod} & $0.318$ & $0.338$ & $0.615$ & $0.619$ & $0.615$ & $0.617$ \\
\texttt{kmer\_123\_mod}   & $\mathbf{0.332}$ & $0.354$ & $\mathbf{0.640}$ & $0.636$ & $\mathbf{0.639}$ & $0.638$ \\
\bottomrule
\end{tabular}
\end{table}


\section{Models and prompts}
\label{app:prompts}

\subsection{Models and decoding settings}
\label{app:models}

Table~\ref{tab:llms} lists the eight designers by the exact identifier sent to
each provider's API, with the reasoning or thinking setting used. Each is set to
that provider's highest available reasoning level, so no designer is
disadvantaged by a weaker decoding budget than another; the settings are not
otherwise tuned, and no model was run more than once per cell. A ninth model,
Claude Fable 5, was included in the ASO runs but returned no parseable function
and is not reported.

\begin{table}[h]
\centering
\caption{The eight designers as configured. The token budget is $128{,}000$ for
every model. Names are the API identifiers sent, not marketing names, and rows
follow the order of Table~\ref{tab:llm-design-results}.}
\label{tab:llms}
\small
\begin{tabular}{llll}
\toprule
Designer LLM & Provider & Model identifier & Reasoning setting \\
\midrule
\xaimark Grok 4.6            & xAI          & \texttt{grok-4.6}         & effort \texttt{xhigh} \\
\kimimark Kimi K3            & Moonshot AI  & \texttt{kimi-k3}          & effort \texttt{max} \\
\claudemark Claude Opus 5    & Anthropic    & \texttt{claude-opus-5}    & thinking \texttt{adaptive}, effort \texttt{max} \\
\geminimark Gemini 3.7 Flash & Google       & \texttt{gemini-3.7-flash} & effort \texttt{high} \\
\musemark Muse Spark 1.2     & Meta         & \texttt{muse-spark-1.2}   & effort \texttt{xhigh} \\
\qwenmark Qwen3.8 Max        & Alibaba      & \texttt{qwen3.8-max}      & thinking enabled \\
\zaimark GLM-5.3             & Z.ai         & \texttt{glm-5.3}          & thinking enabled, effort \texttt{max} \\
\gptmark GPT 5.6 Sol         & OpenAI       & \texttt{gpt-5.6-sol}      & effort \texttt{max}, mode \texttt{pro} \\
\bottomrule
\end{tabular}
\end{table}

\subsection{Prompt composition}

Within each modality, all models receive the same task prompt. The opening
describes the ASO or siRNA task. Both prompts provide the complete reference
transcript without identifying the binding site, then give shared instructions
for computing and returning features. All experiments reported here use the
standard-library environment and the feature-notes addendum
(Table~\ref{tab:prompt-composition}).

The text below is reproduced as sent, except that em-dashes are rendered
as \texttt{--} for typesetting. The byte-exact strings live in the prompt module
of the released code, and a checker script in that repository asserts that every
box below still matches what the harness sends.

\begin{table}[h]
\caption{Prompt composition. One task text and one environment addendum are
always present, and the feature-notes block is enabled throughout. Every result
in this paper uses this single configuration; the blocks are independent
switches, so others are possible but none is reported here.}
\label{tab:prompt-composition}
\centering
\small
\begin{tabular}{llll}
\toprule
arm & task text & environment & feature notes \\
\midrule
\texttt{aso-only+LLM} & full transcript & standard library & yes \\
\bottomrule
\end{tabular}
\end{table}

\subsection{System prompt}

Sent as the system message on every call, in every arm. It fixes the output contract only and says nothing about the problem. \texttt{\{contract\}} below is substituted at call time with the \texttt{compute\_features} signature and its docstring, followed by the feature-notes block when that addendum is enabled.

\begin{promptbox}[][System prompt]
You are an expert computational biologist and Python programmer.

Your task: generate a Python function that computes biologically meaningful features
from a dataset. You MUST implement exactly the following function signature and contract:

{contract}

Rules:
- Return ONLY valid Python code. No markdown code fences. No prose explanations.
- The first two lines of your response must be the required imports:
      import numpy as np
      import pandas as pd
- You may import additional standard-library or installed packages
  (e.g. scipy, math, re, collections).
- Every feature value must be a finite float. Handle edge-cases (empty strings,
  NaN inputs) with sensible defaults (e.g. 0.0).
- Do NOT make network requests or file I/O inside compute_features.
- feature_names must be descriptive snake_case strings, one per feature column.
- CRITICAL -- return type: the function MUST end with exactly:
      return features, feature_names
  where features is np.ndarray shape (n_samples, n_features) and
  feature_names is a plain Python list of strings. Do NOT wrap them in a dict,
  a list, or any other container. The last line of the function must be the return.
- CRITICAL -- syntax correctness: every opening parenthesis (, bracket [, and
  brace {{ must have a matching closing symbol. Keep the script under 150 lines.
  Short, focused implementations are preferred over long complex ones.
\end{promptbox}

\subsection{Task prompt (ASO)}
\label{sec:aso-task-prompt}

Every task prompt has two parts, an opening and the task instructions,
concatenated in that order and sent as a single prompt. The opening is specific
to each modality (ASO or siRNA) and
describes the target RNA knockdown task evaluated here. The task instructions
are shared by both modalities and all four datasets: they explain what the
returned features are used for and state the requirements the function must
meet. This section shows the ASO opening, Section~\ref{sec:sirna-task-prompt}
the siRNA opening, and Section~\ref{sec:shared-instructions} the shared
instructions.

\begin{promptbox}[][ASO task prompt (opening only)]
Antisense oligonucleotides (ASOs) are short synthetic nucleic acid strands that
bind a target messenger RNA by sequence complementarity and cause it to be
degraded, reducing the amount of protein the cell makes from that gene. How
well a given ASO does this varies widely between designs, and predicting it
from the molecule and its target is an open problem.

You are given a dataset of ASOs, each with a measured knockdown value. For each
one you have the oligonucleotide itself and the complete reference transcript of
the gene it targets -- the whole sequence, exactly as it appears in the
reference, with nothing extracted, marked out or precomputed for you. The
dataset description that follows lists every available column, what it holds,
and a real example. Use those column names exactly, and assume no column it does
not list.

Your task is to decide what to measure about these molecules and their targets,
and to implement it. What is worth computing, from which parts of what you are
given, is yours to work out and is the substance of the task.
\end{promptbox}

\subsection{Task prompt (siRNA)}
\label{sec:sirna-task-prompt}

The box shows the siRNA-specific opening. The rest of the prompt is shared
with the ASO task and appears in Section~\ref{sec:shared-instructions},
starting at the heading ``What the features are for''.

What changes is the description of the molecule class, and what deliberately
does not. The duplex is described as double-stranded because that is the
textbook definition; nothing is said about which of the two strands is loaded
into RISC, or that the strands play different roles at all. The HELM annotates
them, so the distinction is present in the \emph{input}, and whether a model
notices it is part of what is measured. Nothing is said either about the target
annotations on these datasets being less reliable than the ASO ones, since
telling a model to distrust its input would hand over a finding.

\begin{promptbox}[][siRNA task prompt (opening only)]
Small interfering RNAs (siRNAs) are short double-stranded RNA duplexes that
reduce the amount of protein a cell makes from a particular gene. How well a
given siRNA does this varies widely between designs, and predicting it from the
molecule and its target is an open problem.

You are given a dataset of siRNAs, each with a measured knockdown value. For
each one you have the duplex itself and the complete reference transcript of the
gene it targets -- the whole sequence, exactly as it appears in the reference,
with nothing extracted, marked out or precomputed for you. The dataset
description that follows lists every available column, what it holds, and a real
example. Use those column names exactly, and assume no column it does not list.

Your task is to decide what to measure about these molecules and their targets,
and to implement it. What is worth computing, from which parts of what you are
given, is yours to work out and is the substance of the task.
\end{promptbox}

\subsection{Task instructions (shared)}
\label{sec:shared-instructions}

\begin{promptbox}[][Task instructions (shared by ASO and siRNA)]
What the features are for
-------------------------
The numbers you return are not the prediction. They are the input matrix of a
supervised machine learning model, which we then train to predict the measured
knockdown value from them:

  - Each row of your output becomes one training example, paired with that
    row's measured value. That value is held by us and is never in the
    dataframe you receive, so you cannot read it, fit to it, or check yourself
    against it while designing.
  - The model is trained and scored by cross-validation: it is fitted on part
    of the rows and its predictions are compared against the measured values of
    rows it was not fitted on. A feature only helps if it carries signal that
    generalises to those held-out rows.
  - Your feature matrix is the entire representation the model has of each
    (oligonucleotide, target) pair. Anything you do not measure, it cannot use.

Design the features for that use. A quantity that plausibly relates to how well
an ASO works, and that varies across these rows, is worth more than one that is
merely easy to compute.

Write a function:

    compute_features(df) -> (features, feature_names)

where `features` is a numpy array of shape (n_rows, n_features) and
`feature_names` is a list of that many strings. Row i of the output must
correspond to row i of the input, because that is how each row is paired with
its measured value. The output is used directly as the model's input matrix, so
it must be numeric and complete.

Requirements:
  - The dataframe contains input columns only. The measured value is not in it.
  - Every entry must be a finite float. Replace NaN and infinity with 0.0.
  - Never drop, add or reorder rows.
  - feature_names must be snake_case and the same length as the number of
    feature columns.
  - Keep compute_features under 150 lines and close every bracket.
  - End the function with: return features, feature_names
\end{promptbox}

\subsection{Dataset descriptions (ASO)}

Prepended to the task prompt and generated per dataset from the frame the model
will actually receive, so it cannot describe a schema that is not sent. Both are
reproduced below verbatim, as sent. They differ only in the dataset name, the row
count and the two worked examples---the column set and every description are
generated by the same code path, so neither dataset is characterized differently
from the other. Two columns reach the model and no others; the
assay covariates, the target gene name, the binding-site position and the
endpoint are all absent, and the harness raises if any column outside the
allowlist would appear here. The oligonucleotide arrives as HELM and its bases
are not sent separately, since the notation already contains them. Note what is
\emph{not} stated: nothing about where the oligonucleotide binds; no summary of
transcript length---a model that attends to the truncated example can see the
scale, but it is never pointed at; and no statistic about how chemistry varies
across the rows, which is likewise recoverable but never volunteered.

\begin{promptbox}[][Dataset description (ASOptimizer)]
Name: hwang_2024_1
Rows: 30749.
Each row gives the complete reference transcript of the
target gene.

The dataframe contains these columns and no others. The measured
value is not among them and is not available to your code.

Columns available to compute_features(df):
  - x                      the ASO in HELM notation, e.g. RNA1{[cEt](G)[sp].d(A)[sp]} -- one sugar(base)linkage triplet per residue, 5'->3', dot-separated inside RNA1{...}. `d` is a DNA sugar and a bracketed tag such as [cEt], [moe] or [lna] is a modified one; the bracketed tag after each residue is the linkage to the next. The base letters inside the parentheses, read in order, are the ASO's sequence   e.g. RNA1{[cEt](G)[sp].[cEt](C)[sp].[cEt](T)[sp].d(... (177 chars)
  - target_transcript      the complete reference transcript of the target gene, DNA alphabet, given in full   e.g. CTAGGCGGCGGCCGCGGCGGCGGAGGCAGCAGCGGCGGCGGCAGTG... (5430 chars)
\end{promptbox}

\begin{promptbox}[][Dataset description (OpenASO)]
Name: mcquisten_2007_1
Rows: 3912.
Each row gives the complete reference transcript of the
target gene.

The dataframe contains these columns and no others. The measured
value is not among them and is not available to your code.

Columns available to compute_features(df):
  - x                      the ASO in HELM notation, e.g. RNA1{[cEt](G)[sp].d(A)[sp]} -- one sugar(base)linkage triplet per residue, 5'->3', dot-separated inside RNA1{...}. `d` is a DNA sugar and a bracketed tag such as [cEt], [moe] or [lna] is a modified one; the bracketed tag after each residue is the linkage to the next. The base letters inside the parentheses, read in order, are the ASO's sequence   e.g. RNA1{d(G)[sp].d(A)[sp].d(T)[sp].d(G)[sp].d(G)[... (167 chars)
  - target_transcript      the complete reference transcript of the target gene, DNA alphabet, given in full   e.g. AGGTTGTCCGGCGCTGTCGCTCGGTTGCGGCGGCTGCGGTTGGCGG... (4190 chars)
\end{promptbox}

\subsection{Dataset descriptions (siRNA)}

Generated per dataset exactly as for the ASO arms, and reproduced below for
both. Two columns reach the model and no others. The duplex column describes the
HELM notation, including that the two strands are separated and annotated, and
stops there. As on the ASO side, the two descriptions differ only in the dataset
name, the row count and the two worked examples: the column set and every
description are generated by the same code path, so neither dataset is
characterized differently from the other.

\begin{promptbox}[][Dataset description (Huesken)]
Name: ichihara_2007_1
Rows: 2431.
Each row gives the complete reference transcript of the
target gene.

The dataframe contains these columns and no others. The measured
value is not among them and is not available to your code.

Columns available to compute_features(df):
  - x                      the siRNA duplex in HELM notation, e.g. RNA1{r(G)p.r(A)p}|RNA2{r(U)p.r(C)p} -- two strands separated by `|`, each a dot-separated run of sugar(base)linkage triplets written 5'->3'. `r` is a ribose sugar, `d` a deoxyribose, and a bracketed tag such as [fl2r] or [sp] is a modification. A trailing $...$ section carries HELM annotations, including a StrandType for each strand. The base letters inside the parentheses of a strand, read in order, are that strand's sequence   e.g. RNA1{r(A)p.r(A)p.r(A)p.r(U)p.r(C)p.r(A)p.r(A)p... (304 chars)
  - target_transcript      the complete reference transcript of the target gene, DNA alphabet, given in full   e.g. CTCCTCCTGCGCGCCCCTCCGCGCGGCCCTCGCAGGGAGTGGGGCT... (4780 chars)
\end{promptbox}

\begin{promptbox}[][Dataset description (Ichihara)]
Name: ichihara_2007_2
Rows: 407.
Each row gives the complete reference transcript of the
target gene.

The dataframe contains these columns and no others. The measured
value is not among them and is not available to your code.

Columns available to compute_features(df):
  - x                      the siRNA duplex in HELM notation, e.g. RNA1{r(G)p.r(A)p}|RNA2{r(U)p.r(C)p} -- two strands separated by `|`, each a dot-separated run of sugar(base)linkage triplets written 5'->3'. `r` is a ribose sugar, `d` a deoxyribose, and a bracketed tag such as [fl2r] or [sp] is a modification. A trailing $...$ section carries HELM annotations, including a StrandType for each strand. The base letters inside the parentheses of a strand, read in order, are that strand's sequence   e.g. RNA1{r(G)p.r(G)p.r(A)p.r(G)p.r(G)p.r(A)p.r(C)p... (280 chars)
  - target_transcript      the complete reference transcript of the target gene, DNA alphabet, given in full   e.g. GACAAATTCCTTGACCCGAGGAGGATAGGGATGTGGCCTTCGGTCT... (3504 chars)
\end{promptbox}

\subsection{Environment addendum: standard library}

The only environment used in this version. Features are derived from sequence
alone. We parse the generated script before it runs and reject any import
outside this set, so the restriction is enforced rather than merely requested,
and we refuse our own package by name: it contains a working binding-site
search, and importing it would substitute our implementation for the model's.

\begin{promptbox}[][Environment addendum: standard library]
Requirements on your environment:
  - numpy, pandas and the Python standard library only. No other third-party
    packages, no network access, no file I/O.
\end{promptbox}

\subsection{Feature-notes addendum}

Appended in every arm. It asks the model to record what each feature measures, why it expects signal, and a confidence, which is the record used for the error analysis.

\begin{promptbox}[][Feature-notes addendum]
Alongside it, define a module-level dict `FEATURE_NOTES` with one entry per
feature name:

    FEATURE_NOTES = {
        "<feature_name>": {
            "what":       "<one sentence: what this feature measures>",
            "why":        "<one sentence: why you chose it, i.e. why you expect
                            it to carry signal>",
            "confidence": <integer 0-100: how confident you are in this feature>,
        },
        ...
    }

It must have exactly one entry per name in feature_names -- no missing keys, no
keys that are not feature names. Build it in a loop if you generate a family of
features programmatically. Keep "what" and "why" to one sentence each, and vary
"confidence" to reflect real differences between your features rather than
assigning them all the same number.
\end{promptbox}


\section{What a designer recorded about its own features}
\label{app:feature-notes}

\begin{figure}[h]
\centering
\IfFileExists{figures/feature-notes.pdf}{%
  \includegraphics[width=\linewidth]{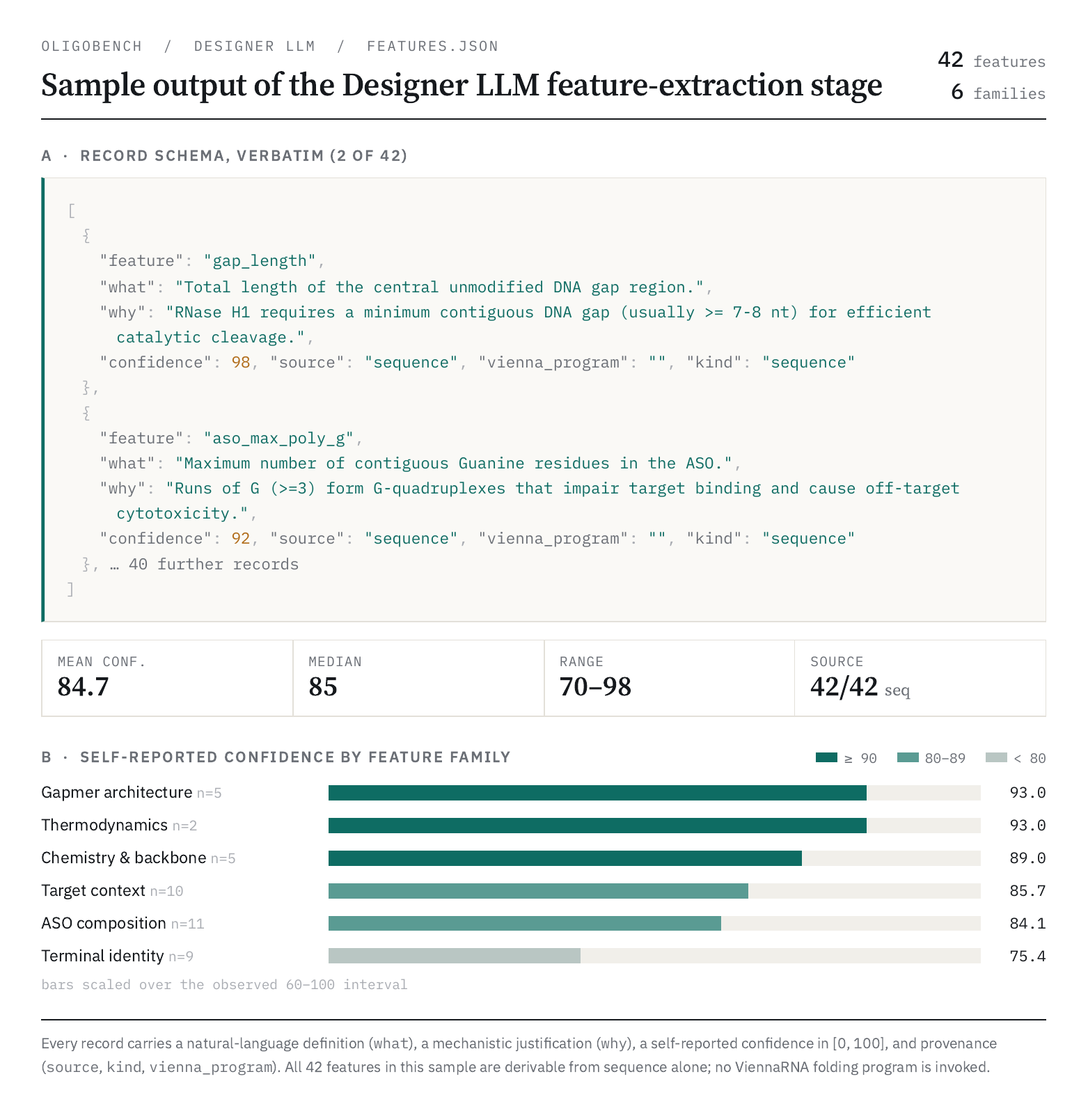}%
}{%
  \fbox{\parbox[c][0.28\textheight][c]{0.94\linewidth}{\centering\ttfamily
  [placeholder]\\[0.5em] figures/feature-notes.pdf}}%
}
\caption{The \texttt{FEATURE\_NOTES} record returned by Gemini 3.7 Flash on
ASOptimizer. (A) Two of the $42$ entries verbatim: the model names each feature,
says what it measures, gives a mechanistic reason for expecting signal, and
scores its own confidence, here $70$ to $98$ with a median of $85$. (B) Mean
self-reported confidence by feature family, from $93$ for gapmer architecture
and duplex thermodynamics down to $75$ for terminal base identity, so the model
discriminates between the parts of its own design it trusts and the parts it
does not. Records like this exist for every model and dataset we ran, which is
what makes the discovered representations auditable rather than opaque.}
\label{fig:feature-notes}
\end{figure}

Alongside the feature function, every designer returns a \texttt{FEATURE\_NOTES}
entry for each feature it defines, giving what the feature measures, why it
expected that quantity to carry signal, and a self-reported confidence
(Appendix~\ref{app:prompts}). We store these notes with the generated code and
the computed matrix for every run, so any number in this paper can be traced
back to the feature that produced it and to the reason the model gave for
computing it. Figure~\ref{fig:feature-notes} shows one such record.

\end{document}